\documentclass[sigconf,nonacm]{acmart}

\usepackage{booktabs}
\usepackage{graphicx}
\usepackage{amsmath}
\usepackage{tikz}
\usepackage{pifont}

\usetikzlibrary{positioning, arrows.meta}

\renewcommand\footnotetextcopyrightpermission[1]{}

\newcommand{\cmark}{\ding{51}}
\newcommand{\xmark}{\ding{55}}
\newcommand{\pmc}[1]{{\scriptsize\,$\pm$#1}}
\begin{document}

\title{One Agent, Many Teams: Learning Pok\'emon VGC Doubles
from Human Replays}

\author{Xin Li}
\authornote{This is a personal project. The views, code and opinions
  expressed here are my own and do not represent those of my current
  or past employers.}
\email{yexun3xiao@gmail.com}
\affiliation{%
  \institution{Google}
  \city{Cambridge}
  \state{MA}
  \country{USA}
}

\begin{abstract}
Competitive Pok\'emon VGC (doubles) is a two-player, partially
observable, simultaneous-move stochastic game in which each player also
coordinates two units: each side brings four of six Pok\'emon, fields
two, and picks a joint action for both every turn without seeing the
opponent's. An irreversible bring-4/lead-2 preview precedes turn one, so
good play depends on the matchup. Prior work established a
specialist--generalist trade-off as the training team set grows. We
train one policy for many teams by cloning a large human replay corpus
and refining it with PPO on a small team pool, and ask which stage
accounts for how well the agent plays a given team.

The system combines a learned bring-4/lead-2 preview model, behavior
cloning from human replays, and PPO against scripted opponents then a
mixture that includes frozen self-play snapshots. We evaluate against
poke-env's scripted players and in a small human playtest. We find that
holding a team out of cloning barely changes how well the agent plays it,
whereas the agent plays best on the teams PPO trained on. Teams as popular
in the replays as those, but never seen by PPO, land between them and
less popular teams. Some of that lead is from PPO, and the rest is from
how often the teams appear in the replays.

\end{abstract}


\maketitle

\section{Introduction}
\label{sec:intro}

Competitive Pok\'emon Video Game Championships (VGC) is the two-versus-two
(``doubles'') format: each player brings four Pok\'emon from a roster of six,
fields two at a time, and wins by knocking out all four the opponent brought.
It is a two-player zero-sum stochastic game in which each player also
coordinates a pair of units, so adversarial reasoning and ally
coordination happen in the same decision.
(1)~\emph{Simultaneous moves:} each player acts without observing the
opponent's choice, so effective play requires reasoning about opponent
behavior, and deterministic policies can be exploitable.
(2)~\emph{Imperfect information:} even under open team sheets, Effort
Values (EVs), natures, and Individual Values (IVs) stay hidden, and those
set speed order and damage thresholds.
(3)~\emph{Multi-unit control:} each turn requires a joint action over two
Pok\'emon from up to $36\times36$ candidate pairs, including combinations
such as redirection, protect-and-setup, and spread damage. Independently
factorized policies cannot represent correlated stochastic choices between
the two slots.
(4)~\emph{Stochasticity:} damage rolls, move accuracy, status application,
and critical hits are all random.
(5)~\emph{Pre-match configuration:} the team-building space is about
$10^{139}$~\cite{vgcbench}; this paper takes teams as given.
(6)~\emph{In-match configuration:} after the match starts and before
turn one, each side sees the opponent's six and simultaneously
chooses which four to bring and which two to lead.
Other benchmark games exhibit subsets of these properties; VGC doubles
combines all of them (Table~\ref{tab:games}).

Recent work introduced VGC-Bench~\cite{vgcbench}, a benchmark on the full
simulator with human replay data and empirical-game-theoretic baselines.
It varies the training support from one to 64 team identities and exposes
a specialist--generalist trade-off: increasing that support lowers
in-support performance against narrower agents. These results establish how
performance changes as the training support grows.

We train one policy for many teams differently: behavior cloning on 813K
human replays, then PPO.

Our system learns both decisions from human replays. A dedicated
transformer predicts the bring-4/lead-2 team-preview choice, and behavior
cloning initializes a shared battle policy. PPO then improves that
policy on a small rollout pool, first against scripted opponents and then
against a mixture that includes frozen self-play snapshots.

We evaluate on the three scripted players from
\texttt{poke-env}~\cite{pokeenv}: \textsc{RandomPlayer},
\textsc{MaxBasePowerPlayer}, and \textsc{SimpleHeuristicsPlayer}
(\textsc{SH}). The first two are sanity checks; \textsc{SH} is the main
opponent, and \S\ref{sec:results} relates our numbers to VGC-Bench's. A
small human playtest complements the scripted evaluation
(\S\ref{sec:analysis:human}).

\paragraph{Contributions.}
\begin{itemize}\setlength{\topsep}{0.4em}\setlength{\itemsep}{0.25em}\setlength{\parsep}{0pt}
  \item An opponent-conditioned bring-4/lead-2 preview model, which helps
  against \textsc{SH} (Table~\ref{tab:main}).

  \item A per-team piloting score, Eq.~\eqref{eq:pilot}, showing that
  different kinds of teams contribute differently to the win rate
  (Table~\ref{tab:pilot}).

  \item Holding a team out of cloning leaves the agent's score on it
  statistically equivalent (Table~\ref{tab:pilot}, in-corpus vs.\
  held-out).

  \item Diagnoses of PPO training and replay popularity
  (Table~\ref{tab:pilot}). Teams that declare no game mode more often
  have lower piloting scores (Figure~\ref{fig:modes}), and
  search performs worse due to complexity in damage estimation
  (Table~\ref{tab:search}).
\end{itemize}

\section{Background and Related Work}
\label{sec:background}

\subsection{Why VGC doubles is hard}

\begin{table*}[t]\centering\small
\begin{tabular}{lccccccc}
\toprule
& Simul. & Imperf. & Stoch. & Multi-unit & Pre-match & In-match & Mixed \\
& moves & info & & control & config. & config. & eq.\ req. \\
\midrule
Chess       & \xmark & \xmark & \xmark & \xmark & \xmark   & \xmark & \xmark \\
Go          & \xmark & \xmark & \xmark & \xmark & \xmark   & \xmark & \xmark \\
Poker       & \xmark & \cmark & \cmark & \xmark & \xmark   & \xmark & \cmark \\
Stratego    & \xmark & \cmark & \xmark & \xmark & \cmark   & \xmark & \cmark \\
StarCraft   & \cmark & \cmark & \cmark & \cmark & (\cmark) & \xmark & \cmark \\
Dota~2      & \cmark & \cmark & \cmark & (\cmark) & (\cmark) & \cmark & \cmark \\
VGC doubles & \cmark & \cmark & \cmark & \cmark & \cmark   & \cmark & \cmark \\
\bottomrule
\end{tabular}
\caption{VGC doubles is the only row with an unqualified mark in every
column; parentheses mark a weaker or optional form. \emph{Multi-unit
control}: one player issues a joint action over several units in the same
turn. \emph{Pre-match config.}: irreversible strategy selection before play
(Stratego setup, StarCraft race, Dota~2 role), versus a
$\sim\!10^{139}$ team-building space in VGC. \emph{In-match config.}: a
strategic decision after the match starts but before the first turn (Dota~2
hero draft, VGC team preview). \emph{Mixed eq.\ req.}: a pure strategy is
exploitable, so optimal play must randomize.}
\label{tab:games}
\end{table*}

VGC doubles couples an irreversible pre-battle selection with repeated
simultaneous joint actions under hidden state. Because abilities and field
effects interact across turns, both decisions are strongly team dependent.

\begin{figure*}[t]
\centering
\includegraphics[width=0.46\linewidth]{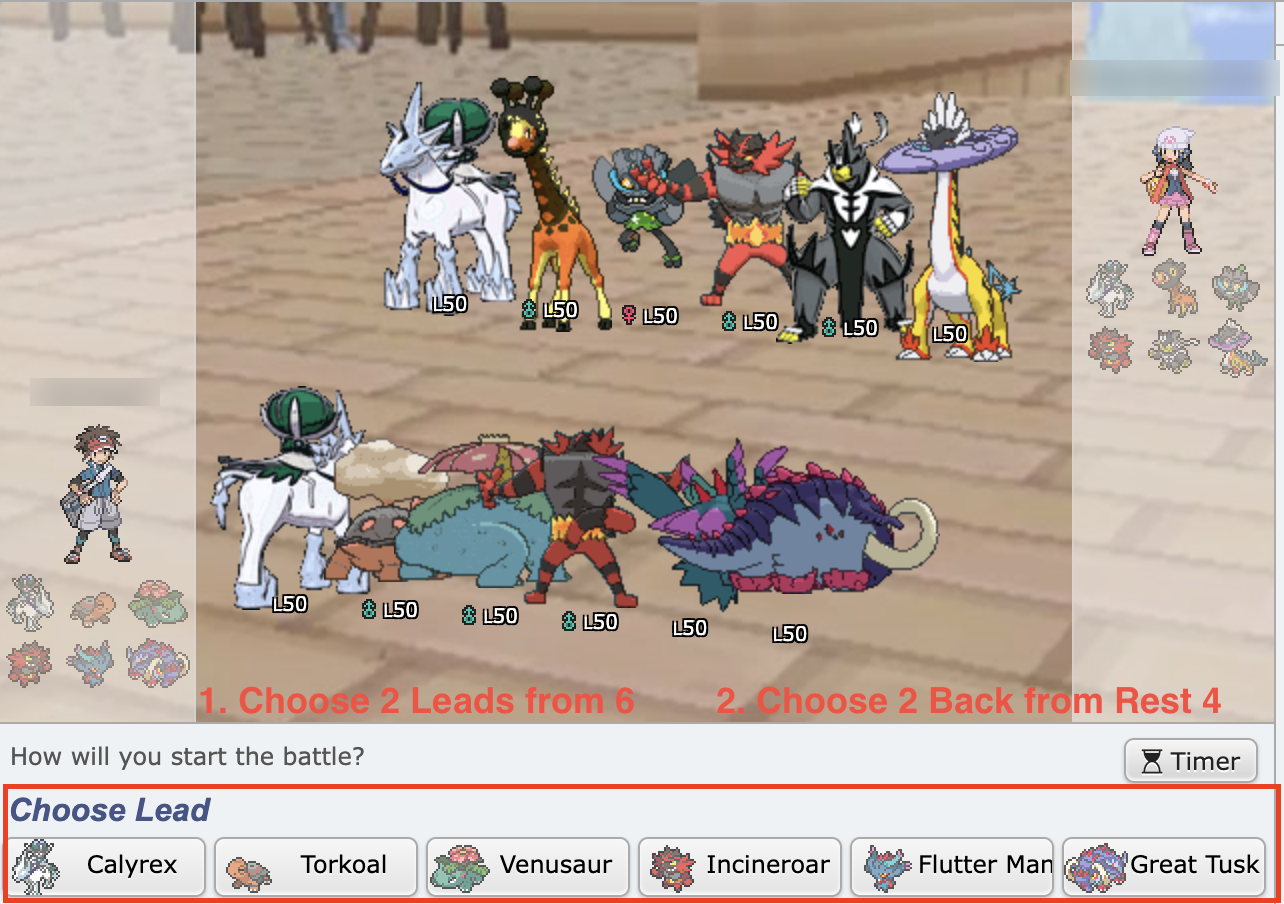}
\hfill
\includegraphics[width=0.46\linewidth]{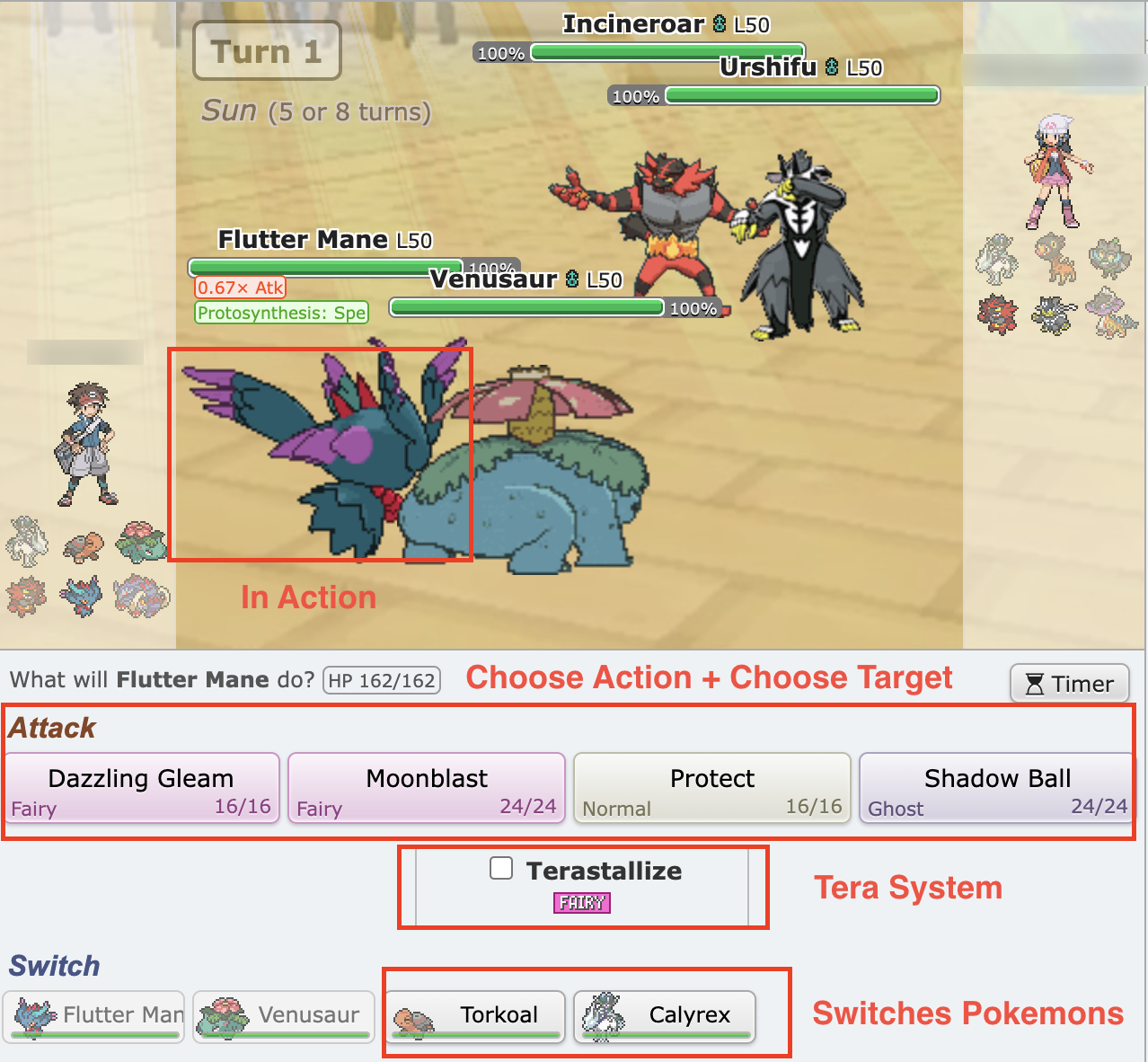}
\caption{The two decision phases on Pok\'emon Showdown~\cite{showdown}, the
simulator used by our replays and agent. Left: team preview. Right: a
mid-battle turn.}
\label{fig:tp}
\end{figure*}

\paragraph{Team preview under imperfect information.} Before the first turn,
each player sees both six-Pok\'emon rosters and must commit to bringing four and
leading two (Figure~\ref{fig:tp}, left). Both sides choose simultaneously;
neither observes the other's selection, and the decision is irreversible.
Preview determines which resources and opening positions are available for
the rest of the battle, making it structurally different from turn-level
control.

\paragraph{Combinatorial action space.} During battle, each active slot may
use a move with a legal target or switch to a benched Pok\'emon
(Figure~\ref{fig:tp}, right). Once-per-battle Terastallization adds a flagged
copy of each move while unused, giving up to 36 candidates per slot and
$36\times36$ joint pairs. The legal set changes with the state. More
importantly, the value of one slot's action depends on the other through
targeting, speed order, priority, protection, and spread damage.

\paragraph{Simultaneous moves and hidden state.} Each turn is a normal-form
stage in which both players commit without observing the other's action.
Mixed strategies are therefore necessary in general~\cite{nash1951}, and the
sequence of turns forms a zero-sum stochastic game with simultaneous
actions~\cite{shapley1953,littman1994}. Open team sheets reveal species, item,
ability, moves, and Terastal type, but hide EVs, IVs, and nature, which affect
speed order and damage thresholds. Together with random damage, accuracy, and
status effects, this requires reasoning over uncertain transitions and
opponent behavior rather than a deterministic game tree.

\paragraph{Team-dependent strategy.} Abilities, items, speed tiers, weather,
terrain, Tailwind, and Trick Room create persistent interactions across
turns. Consequently, optimal play depends on the pair of teams as well as the
current board. We take teams as given: the learning problem is to share one
policy across many compositions while making a matchup-dependent preview
choice.

\subsection{Related work}
\paragraph{VGC-Bench~\cite{vgcbench}.} The closest work provides the
full-simulator Gen-9 VGC environment, human open-team-sheet replays, and
baselines spanning heuristics, LLMs, behavior cloning, and PSRO-family
training~\cite{psro,doubleoracle}. It trains agents on 1, 4, 16, and 64
teams and evaluates them in cross-play, against heuristics including
\textsc{SH}, against approximate exploiters, and on 72 unseen teams. As the
training set grows, in-support performance against narrower agents falls
while cross-play performance on unseen teams improves. Behavior-cloning
initialization is consistently strong across its settings, which motivates
our BC-initialized pipeline. VGC-Bench represents preview as two joint
switch-in actions inside the battle, with an option to sample it randomly;
we train a dedicated opponent-conditioned preview model. We use its public
replay release (\S\ref{sec:data}) in a later 813K-log snapshot.

\paragraph{Generalization across training levels.} Deep RL agents trained
on a finite set of levels score higher on those levels than on new
ones~\cite{zhang2018overfitting,cobbe2019coinrun,cobbe2020procgen}, a
problem surveyed by Kirk et al.~\cite{kirk2023survey}. Team compositions
play the role of levels here, with two differences. Exposure differs by
stage: cloning sees tens of thousands of compositions and PPO sees 100.
And compositions are unequally common, so a rollout pool drawn from
replays and the replay corpus itself concentrate on the same popular
teams. We therefore compare the PPO pool with a popularity-matched control
pool drawn the same way (\S\ref{sec:results}). OpenAI Five likewise trained on a
restricted hero pool~\cite{openaifive}.

\paragraph{Other Pok\'emon agents.} Metamon~\cite{metamon} applies offline RL
and transformers to Showdown \emph{singles} in Generations~1--4, without a
search tree, and is anchored on the human ladder.
Pok\'e\-LLMon and Pok\'e\-Champ~\cite{pokellmon,pokechamp} are LLM agents
for singles; Pok\'e\-Champ adds minimax search. Search bots such as
foul-play~\cite{foulplay} also target singles. These agents do not face
doubles-specific joint actions, ally targeting, spread damage, or
redirection. The VGC AI Competition~\cite{vgcai} uses VGC rules but a
simplified engine. We instead study full-simulator doubles and evaluate one
policy across many team identities.

\paragraph{Methods we build on.} We use PPO~\cite{ppo}, transformer
encoders~\cite{transformer} for the lead and state models, behavior
cloning~\cite{pomerleau1991} from replays, self-play against a growing pool of
frozen past opponents~\cite{alphastar,psro}, and potential-based
shaping~\cite{ng1999} in the reward (\S\ref{sec:system:train}).

\section{System}
\label{sec:system}

\subsection{System overview}
\label{sec:system:overview}
\label{sec:setting}

A single preview model and battle policy are shared across all team
compositions. Both condition on the two rosters, allowing matchup-specific
decisions without a separate policy for each team. The preview transformer
selects the four Pok\'emon to bring and the pair to lead
(\S\ref{sec:system:lead}). The battle policy combines a relational state
encoder, an autoregressive joint-action factorization, and candidate-based
scoring for state-dependent legal actions (\S\ref{sec:system:state}).

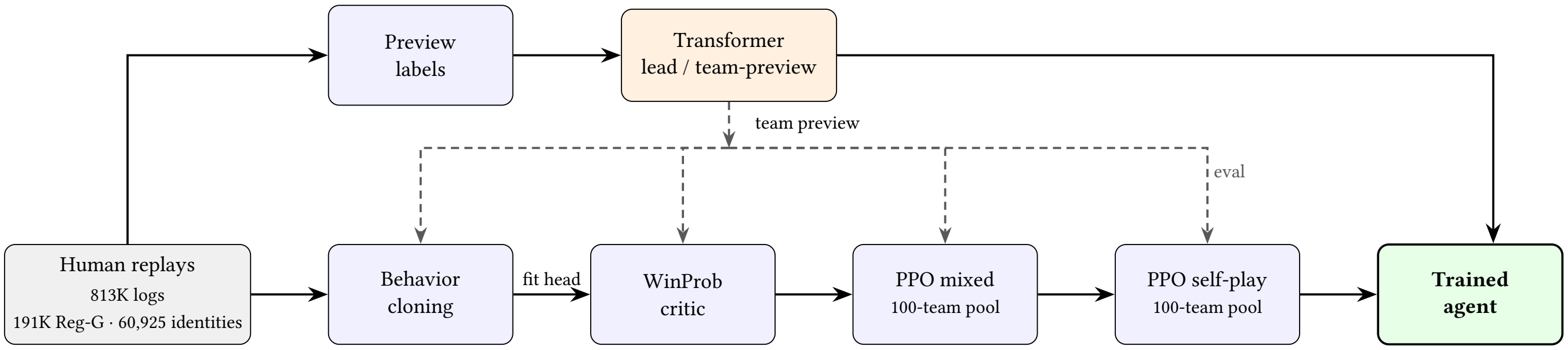
\begin{figure*}[t]
\centering
\resizebox{\linewidth}{!}{%
\begin{tikzpicture}[
  node distance=7mm and 10mm,
  every node/.style={font=\small},
  data/.style={draw, rounded corners, align=center, minimum height=13mm,
               minimum width=27mm, fill=gray!12},
  stage/.style={draw, rounded corners, align=center, minimum height=13mm,
                minimum width=24mm, fill=blue!6},
  lead/.style={draw, rounded corners, align=center, minimum height=12mm,
               minimum width=28mm, fill=orange!12},
  agent/.style={draw, thick, rounded corners, align=center, minimum height=13mm,
                minimum width=24mm, font=\small\bfseries, fill=green!10},
  arr/.style={-{Stealth[length=2.6mm]}, thick},
  feed/.style={-{Stealth[length=2.2mm]}, thick, densely dashed, gray!70!black},
]
  \node[data]  (replays) {Human replays\\[1pt]{\footnotesize 813K logs}\\
                          {\footnotesize 191K Reg-G · 60{,}925 identities}};
  \node[stage, right=of replays] (bc)   {Behavior\\cloning};
  \node[stage, right=of bc]      (wp)   {WinProb\\critic};
  \node[stage, right=of wp]      (mix)  {PPO mixed\\{\footnotesize 100-team pool}};
  \node[stage, right=of mix]     (ppo)  {PPO self-play\\{\footnotesize 100-team pool}};
  \node[agent, right=of ppo]     (agent){Trained\\agent};
  \node[stage, above=18mm of bc]   (parse) {Preview\\labels};
  \node[lead, right=14mm of parse] (lead) {Transformer\\lead / team-preview};
  \draw[arr] (replays) -- (bc);
  \draw[arr] (bc) -- node[above, font=\footnotesize] {fit head} (wp);
  \draw[arr] (wp)  -- (mix);
  \draw[arr] (mix) -- (ppo);
  \draw[arr] (ppo) -- (agent);
  \draw[arr] (replays.north) |- (parse.west);
  \draw[arr] (parse) -- (lead);
  \draw[feed] (lead.south) -- ++(0,-6mm) coordinate (bus);
  \node[font=\footnotesize, anchor=west, fill=white, inner sep=1pt]
        at ([xshift=3mm,yshift=-3mm]lead.south) {team preview};
  \draw[feed] (bus) -| (bc.north);
  \draw[feed] (bus) -| (wp.north);
  \draw[feed] (bus) -| (mix.north);
  \draw[feed] (bus) -| (ppo.north)
        node[pos=0.62, right=1pt, font=\footnotesize, fill=white, inner sep=1pt] {eval};
  \draw[arr] (lead.east) -| ([xshift=3mm]agent.north);
\end{tikzpicture}}
\caption{Training pipeline. Human replays provide preview labels for
the team-preview transformer and turn-level state--action pairs for behavior
cloning. A win-probability critic is fit on the cloned representation. PPO
then refines the policy on a retained 100-team Reg-G rollout pool, first
against scripted opponents and subsequently against a mixture that includes
frozen policy snapshots. The preview model supplies bring-4/lead-2 selections
throughout training and evaluation.}
\label{fig:pipeline}
\end{figure*}

Training proceeds from replay supervision to reinforcement learning
(Figure~\ref{fig:pipeline}). Human preview choices supervise the preview
model, and turn-level state--action pairs initialize the battle policy by
behavior cloning on the large replay corpus. A win-probability head is fit
on the shared representation before PPO trains on a 100-team rollout pool,
first against scripted opponents and then against a mixture that includes
frozen policy snapshots. The preview encoder supplies roster embeddings to
the battle policy, while its selection head is invoked at the start of
every simulated and evaluation battle.

\subsection{Data}
\label{sec:data}

\paragraph{Corpus.} We use the public VGC-Bench replay release
\cite{vgcbench}, distributed as \texttt{vgc-battle-logs-sv}~\cite{vgcdata}.
The snapshot contains 813K Generation-9 open-team-sheet (OTS) battle logs.
Our parser reconstructs, for both players and at each decision point, the
observation, legal action set, and selected action without using information
from later turns.

The supervised stages use eligible logs from the full snapshot after
identity exclusion. The preview model pools Regulation~G with five adjacent
regulations (\S\ref{sec:system:lead}); behavior cloning uses the same broad
replay source. PPO and evaluation are restricted to Regulation~G. Its
191{,}016 games contain 60{,}925 distinct six-species identities before the
split. After reserving 1{,}500 identities, 59{,}425 remain eligible for
supervised training. PPO refines the cloned policy on a retained pool of 100
Reg-G identities. Broad roster exposure therefore comes from replay
supervision, and PPO refines the policy on a small pool.

OTS records species, item, ability, moves, and declared Terastal type, but
not Effort Values, nature, or Individual Values. We use tournament-legal
placeholder values for these unrecoverable fields when reconstructing teams
for the simulator.

\paragraph{Held-out teams.}
\label{par:holdout}
A battle-level split would place recurring compositions in both supervised
training and evaluation. We instead define identity as the unordered set of
six species, irrespective of listing order, items, moves, or stat allocation.
The excluded set contains 1{,}500 identities, partitioned into three disjoint
500-team evaluation pools. A replay is removed from supervised training if
either player's identity is excluded, and PPO rollout teams are sampled only
from retained identities.
Every species in an excluded identity also occurs in retained training
data, so the split tests new combinations of known species. Teams that
differ by a single species can fall on opposite sides of the split.

\subsection{Learned team preview}
\label{sec:system:lead}

Team preview irreversibly determines the four Pok\'emon available to the
battle policy and the pair that starts on the field. We model it separately
from turn-level control with a transformer conditioned on both rosters.

\paragraph{Supervision.} Each parsed battle supplies up to two preview
samples, one from each player, so losing players' choices are used too.
After replay-quality and identity filters, pooling Regulation~G with five
adjacent regulations yields 998{,}500 samples for the deployed preview model.

\paragraph{Architecture.} Each roster is represented by six Pok\'emon
with nine categorical fields per Pok\'emon: species, item, ability, four
moves, and two types. A shared transformer encoder
($D_{\mathrm{model}}{=}256$, 4 layers, 8 heads) processes each roster.
Each state $h_i$ for our Pok\'emon cross-attends to the opponent roster,
making its score matchup-dependent.

Three output heads score whether each Pok\'emon is brought, whether it leads,
and which lead pair is selected. The pair head scores all
$\binom{6}{2}=15$ candidates from
$[h_i,\,h_j,\,h_i\!\odot\!h_j]$, allowing pair-specific interactions rather
than only independent member scores. The encoder also supplies team
embeddings to the battle policy.

\subsection{Battle state and action encoding}
\label{sec:system:state}

The battle policy compares tactical relations among twelve Pok\'emon and
coordinates two actions whose legal candidates change with the state. A
relational encoder represents the first problem; autoregressive
candidate-based scoring represents the second.

\paragraph{State encoding.} The state contains twelve Pok\'emon tokens
(six per side) and one field token. Each Pok\'emon token has 49
features, including HP, status, stat stages, knockout thresholds, speed
comparisons against both opposing active Pok\'emon, Terastal payoff, and
role indicators such as Intimidate, Fake Out, redirection, and speed
control. The field token has 22 features for weather, terrain, Tailwind,
Trick Room, and other field conditions. These features form a
610-dimensional input to a relational transformer. Its output
$h(s)\in\mathbb{R}^{384}$ is concatenated with two 256-dimensional team
embeddings from the preview encoder, producing an 896-dimensional
representation shared by the policy and value heads.

\paragraph{Joint action factorization.} Independent slot policies,
$\pi_A(a_A\mid s)\pi_B(a_B\mid s)$, cannot represent correlated
randomization between allied actions. We instead use
\begin{equation}
\pi(a_A,a_B\mid s)
=\pi_A(a_A\mid s)\,\pi_B(a_B\mid s,a_A).
\label{eq:autoreg}
\end{equation}
Slot~B's scorer receives the selected feature representation of
slot~A's action. Slots~A and~B denote Showdown's fixed left and right
field positions. Either autoregressive order can represent a joint
distribution; we fix the left-to-right order throughout training and
evaluation.

\paragraph{Candidate-based action scoring.} A slot-level action is a
\emph{(move, target)} pair or a switch. For slot $k$, each legal
candidate $a\in\mathcal{A}_k(s)$ is represented by a 29-dimensional
feature vector $\varphi(a)$. The scorer applies a softmax only over the
current legal set:
\begin{equation}
\pi_k(a\mid s,c_k)\propto
\exp f_k\bigl(h(s),\varphi(a),c_k\bigr),
\qquad a\in\mathcal{A}_k(s),
\label{eq:pointer}
\end{equation}
where $c_A$ is empty and $c_B=\varphi(a_A)$. Candidate enumeration order
is not an input, so permuting the candidates permutes the output
probabilities.

The 29 features describe action type, target, estimated damage, type
effectiveness, priority, switching, and doubles-specific effects such as
redirection, setup, ally support, side-wide protection, and spread damage.
They also mark immediate knockouts, currently ineffective actions, commitment
from Choice items, and Terastallization. Spread estimates apply the doubles
$0.75$ modifier and account for ally damage when relevant. A flagged copy of
each move lets the policy choose Terastallization and the associated move
jointly. Candidates with identical feature vectors necessarily receive the
same score; \S\ref{sec:analysis:plateaus} examines the effect of such
collisions.

\subsection{Behavior cloning and PPO self-play}
\label{sec:system:train}

\paragraph{Optimization.} Behavior cloning~\cite{pomerleau1991} initializes
the battle policy from human state--action pairs by maximizing action
likelihood. A calibrated win-probability head is then fit on the shared
encoder. PPO~\cite{ppo} optimizes expected battle return in two phases over
the 100-team rollout pool. The first uses random, max-base-power, a rule-based
heuristic, and poke-env's~\cite{pokeenv} Tera-capable
\textsc{SimpleHeuristicsPlayer}. The second adds a growing pool of frozen
policy snapshots while retaining the scripted opponents as anchors.

\paragraph{Reward.} Terminal outcomes provide limited credit assignment
for multi-turn setup and positioning. For a non-terminal state, we
define
\begin{equation}
\phi(s)=c_{\mathrm{KO}}\tfrac{\mathrm{KO}^{+}-\mathrm{KO}^{-}}{N}
       +c_{\mathrm{HP}}\Delta\overline{\mathrm{hp}}
       +c_{\mathrm{boost}}\Delta\mathrm{boost}
       +c_{\mathrm{WP}}\bigl(2P(\mathrm{win}\mid s)-1\bigr),
\label{eq:phi}
\end{equation}
where the differences compare our side with the opponent and $N$ is the
number of brought Pok\'emon. We set $\phi$ at a terminal state to the
outcome, $+1$ for a win and $-1$ for a loss, and use
$r_t=\phi(s_{t+1})-\phi(s_t)$.

The knockout and HP terms measure immediate material advantage. The
boost term assigns credit when setup changes the threat state before
damage occurs. The win-probability head is trained during PPO with an
auxiliary terminal-outcome loss and captures progress not represented
by the hand-crafted terms. The HP coefficient is annealed to zero to
reduce pressure toward the short-horizon damage objective used by the
scripted baselines.

For a fixed potential and an undiscounted return, potential differences
telescope across a trajectory. The policy-invariance result of
Ng et al.~\cite{ng1999} instead uses
$\gamma\phi(s_{t+1})-\phi(s_t)$. Our implementation omits $\gamma$ and
updates the learned win-probability term during training, so the shaping
aids credit assignment without that exact invariance guarantee.

\subsection{Implementation and compute}
\label{sec:system:compute}

The preview model and behavior-cloned policy each require approximately
20 GPU-hours on one RTX~4090 host with 96\,GB RAM. PPO runs on an Apple
M4~Pro. Training stopped when the \textsc{SH} win rate on the held-out
pools showed no trend over the self-play phase.

\section{Experimental Setup}
\label{sec:setup}

\paragraph{Team pools.} We reserve 1{,}500 Reg-G identities as an identity-level
held-out set and partition them into three disjoint 500-team pools
($p_{00}$--$p_{02}$). These identities are excluded from replay supervision
and from the PPO rollout file (\S\ref{par:holdout}). Three 500-team
\emph{in-corpus} pools use identities that were eligible for supervision;
3 of their 1{,}500 identities overlap the 100 PPO teams. The PPO rollout
file was drawn by shuffling Reg-G replay files and keeping the first 100
distinct identities, so it favours identities that recur across many
replays. A matched-$N$ in-corpus pool of 100 identities, drawn uniformly
after excluding the PPO file, uses the same within-pool pairing. The next
100 identities of the PPO file's own draw, which PPO never used, form a
popularity-matched pool. The in-corpus/held-out split in
Table~\ref{tab:main} is about preview/BC eligibility.

\paragraph{Reading Table~\ref{tab:pilot}.}
The Protocol~B cells isolate three comparisons. The three $N{=}100$ rows
share within-pool pairing. The PPO and popularity-matched rows are drawn by
the same procedure and differ only in PPO exposure. The popularity-matched
and matched-$N$ rows differ only in how the teams were drawn. The in-corpus
and held-out rows hold $N{=}1{,}500$ and differ only in preview/BC
eligibility. Both have essentially no PPO exposure
($3/1{,}500$ and $0/1{,}500$). The PPO row pairs inside the 100-team file.

\paragraph{Protocol A: pooled performance.} On each pool, the learned policy
plays 1{,}000 battles against each scripted opponent. We draw 500 team pairs
under a fixed per-pool seed and play every pair twice, swapping which policy
pilots which team, so team strength cancels in the pooled rate. A second
pairing seed provides a robustness check (\S\ref{sec:results}). We report
mean $\pm$ standard deviation over the three pools. In
Tables~\ref{tab:main} and~\ref{tab:pilot} the battle policy samples its
actions from $\pi$, and the learned preview model takes its highest-scoring
selection.

\paragraph{Protocol B: per-team score.} A pooled rate does not show whether
play is even across teams, while raw per-team win rate also reflects the
team's intrinsic strength. We therefore use a balanced role assignment.
Within a pool of $N$ teams, we construct $Nk$ directed pairings with
$k{=}250$. Every team appears exactly $k$ times under the learned policy
and $k$ times under \textsc{SH}. For each 500-team pool this is 125{,}000
battles; for the 100-team PPO rollout file it is 25{,}000. Let
$w_{\mathrm{agent}}(A)$ be the learned policy's win rate when piloting
team $A$, and let $w_{\textsc{SH}}(A)$ be \textsc{SH}'s win rate when
piloting the same team. We define
\begin{equation}
p_{\mathrm{pilot}}(A)=\tfrac{1}{2}
  \big(w_{\mathrm{agent}}(A)+1-w_{\textsc{SH}}(A)\big).
\label{eq:pilot}
\end{equation}
Assigning $A$ equally often to both policies reduces confounding by its
intrinsic strength. Under this schedule, $p_{\mathrm{pilot}}(A)=0.5$ denotes
parity in piloting $A$ relative to the pool, and the mean of
\eqref{eq:pilot} equals the learned policy's overall win rate on the same
schedule.

\paragraph{Baseline ladder.} We evaluate against a graded ladder of
poke-env~\cite{pokeenv} scripted opponents on the Pok\'emon Showdown
simulator~\cite{showdown}: \textsc{RandomPlayer},
\textsc{MaxBasePowerPlayer}, and the Tera-capable
\textsc{SimpleHeuristicsPlayer} (\textsc{SH}). The first two are sanity
checks and \textsc{SH} is the main opponent.

\paragraph{Metrics.} We report pooled win rate, the distribution of
$p_{\mathrm{pilot}}$ over teams, and the coverage fraction
$\Pr[p_{\mathrm{pilot}}\ge0.5]$. To describe heterogeneity beyond finite-game
noise, we also subtract the binomial sampling-variance approximation
$\bar p(1-\bar p)/(2k)$ from the observed per-team variance.

\paragraph{Reproducibility.} All battles run through \texttt{poke-env}
0.15.0~\cite{pokeenv} on a local Pok\'emon Showdown
server~\cite{showdown}, in the single-game Regulation~G format
\texttt{gen9vgc2025regg}.
Open team sheets omit stat allocation, so every reconstructed Pok\'emon is
level 50 with a neutral nature and 252 HP / 4 Sp.\ Def / 252 Speed EVs, for
both players. The held-out and in-corpus pools each come from one seeded
draw, and Protocol~A pairs teams with seed 42, with seed 123 as the
robustness check.

\section{Results}
\label{sec:results}

\subsection{Ladder and component ablations}
Table~\ref{tab:main} is the system card: win rate against the poke-env
ladder on three disjoint 500-team pools (1{,}000 battles each), for the
full pipeline and three leave-one-out ablations. In-corpus identities
were eligible for preview and cloning, and PPO used 3 of them; held-out
identities appear in no training stage.

\begin{table*}[t]
\centering
\caption{Win rate (\%) against the scripted ladder, mean$\pm$std over three
disjoint 500-team pools (1{,}000 battles per pool, teams swapped between sides).
In-corpus identities were eligible for preview/BC supervision (PPO used 3
of them); held-out identities appear in no training stage. Ablations remove one
component from the full system: without PPO reduces to behavior cloning;
without the learned lead uses a random bring-4/lead-2 selection.}
\label{tab:main}
\small
\setlength{\tabcolsep}{6pt}
\begin{tabular}{l ccc c ccc}
\toprule
& \multicolumn{3}{c}{In-corpus ($3{\times}500$)} & & \multicolumn{3}{c}{Held-out ($3{\times}500$)} \\
\cmidrule(lr){2-4}\cmidrule(lr){6-8}
Config & \textsc{Rand} & \textsc{MaxP} & \textsc{SH} & & \textsc{Rand} & \textsc{MaxP} & \textsc{SH} \\
\midrule
\textbf{Lead+BC+PPO (full)}
 & 95.2\pmc{0.6} & 66.4\pmc{1.2} & \textbf{55.2}\pmc{3.1} & &
   95.6\pmc{0.5} & 66.3\pmc{0.5} & \textbf{55.9}\pmc{0.3} \\
\quad $-$ PPO \; (BC only)
 & 84.3\pmc{0.8} & 30.0\pmc{0.7} & 22.2\pmc{2.9} & &
   85.8\pmc{1.1} & 29.3\pmc{0.5} & 21.8\pmc{1.4} \\
\quad $-$ Lead \; (random lead)
 & 94.9\pmc{0.8} & 61.6\pmc{1.2} & 49.4\pmc{1.7} & &
   94.8\pmc{0.8} & 59.8\pmc{1.5} & 51.1\pmc{1.2} \\
\quad $-$ BC \; (PPO from scratch)
 & 94.0\pmc{0.5} & 61.5\pmc{2.4} & 49.5\pmc{1.5} & &
   94.1\pmc{1.0} & 61.3\pmc{0.1} & 51.4\pmc{0.9} \\
\bottomrule
\end{tabular}
\end{table*}

Against \textsc{SH}, the full system wins $55.2\%$ on in-corpus pools
(standard deviation $3.1$ points across pools) and $55.9\%$ held-out.
Random and max-base-power are sanity checks. Removing PPO yields
$22.2\%$, a $33.0$-point drop; this row is the pipeline's initialization
rather than a separately tuned baseline. Replacing
the learned preview with random selection yields $49.4\%$
($-5.8$ points). Training PPO without the BC initialization yields
$49.5\%$ ($-5.7$ points). PPO is the largest marginal effect; the learned
preview and BC initialization each add about five points.

Protocol~A cannot resolve the in-corpus/held-out difference: a second
pairing seed reverses its sign ($55.7\%$ in-corpus, $54.9\%$ held-out).
The ranking of pools does repeat, with the same in-corpus pool weakest and
the same one strongest under both seeds. Protocol~B, below, separates
cloning exposure from PPO exposure with far more battles per condition.

\subsection{Cloning holdout on teams outside PPO}
The in-corpus and held-out rows of Table~\ref{tab:pilot} differ only in
whether cloning saw the team. Their per-team histograms overlap
(Figure~\ref{fig:perteam}). The difference in mean score is $0.008$.
Holding a team out of cloning barely changes how well the agent plays it.

\begin{table}[ht]
\centering
\caption{Protocol~B $p_{\mathrm{pilot}}$ vs.\ \textsc{SH}
($k{=}250$; mean$\pm$SE). PPO and Pop.\ match are drawn by replay
frequency; Match $N$ is drawn uniformly over identities.}
\label{tab:pilot}
\small
\setlength{\tabcolsep}{3pt}
\begin{tabular}{@{}l r cc cc@{}}
\toprule
Set & $N$ & Preview/BC & PPO & Mean $p_{\mathrm{pilot}}$ & $\%>0.5$ \\
\midrule
PPO & 100 & eligible & $100/100$ & $0.634\pm0.008$ & $97.0$ \\
Pop.\ match & 100 & eligible & $0/100$ & $0.592\pm0.008$ & $86.0$ \\
Match $N$ & 100 & eligible & $0/100$ & $0.559\pm0.007$ & $79.0$ \\
In-corpus & 1{,}500 & eligible & $3/1{,}500$ & $0.562\pm0.002$ & $80.3$ \\
Held-out & 1{,}500 & excluded & $0/1{,}500$ & $0.554\pm0.002$ & $77.6$ \\
\bottomrule
\end{tabular}
\end{table}

\subsection{The PPO teams, and popularity}
\label{sec:results:pop}
The three $N{=}100$ rows of Table~\ref{tab:pilot} share the same pairing.
The agent scores highest on the 100 PPO teams. Uniformly drawn teams score
$0.075$ lower, in line with the $1{,}500$-team in-corpus mean, so pool size
is not the cause. The PPO teams were drawn by replay frequency, so they are
also popular. Equally popular teams that PPO never used land in between:
of the $0.075$ gap, $0.042$ is PPO and $0.033$ is popularity. The $0.033$
may come from cloning, which sees popular teams more often, or from
\textsc{SH} playing those teams worse. The rows do not separate these
accounts. The $0.042$ mixes piloting the 100 teams with facing them,
because both sides draw from that file.

\paragraph{Relation to VGC-Bench.} VGC-Bench reports its BC-initialized
agents at $80$--$83\%$ against \textsc{SH} with 64 training teams, measured
in-support: both players draw from the agent's own teams~\cite{vgcbench}.
The matching cell here is the PPO row of Table~\ref{tab:pilot}, where the
agent wins $63.4\%$ and its BC initialization alone $27.6\%$. PPO's gain
over its cloned start, $+36$ points, is in line with theirs ($+31$ to
$+35$). The setups use different regulations (G here, I there) and stat
spreads, so absolute rates are not directly comparable.

\subsection{Variation across teams}
\begin{figure}[ht]
  \centering
  \includegraphics[width=\linewidth]{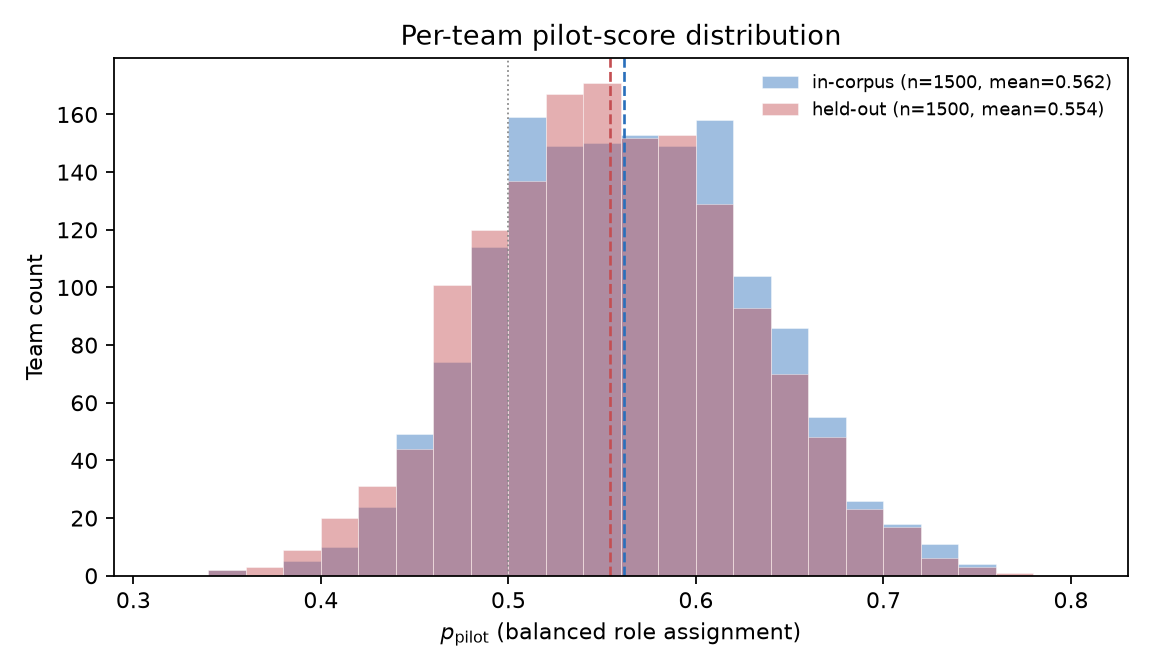}
  \caption{Per-team pilot scores for in-corpus and held-out compositions.
  Both sets lie outside the PPO rollout file.}
  \label{fig:perteam}
\end{figure}
Within the in-corpus and held-out sets, most of the per-team spread
remains after subtracting a binomial sampling approximation at
$k{=}250$ (Figure~\ref{fig:perteam}). The left tail, including
declared modes, is taken up in \S\ref{sec:analysis:archetype}.

\section{Analysis and Diagnosis}
\label{sec:analysis}

\begin{figure*}[t]
  \centering
  \includegraphics[width=\linewidth]{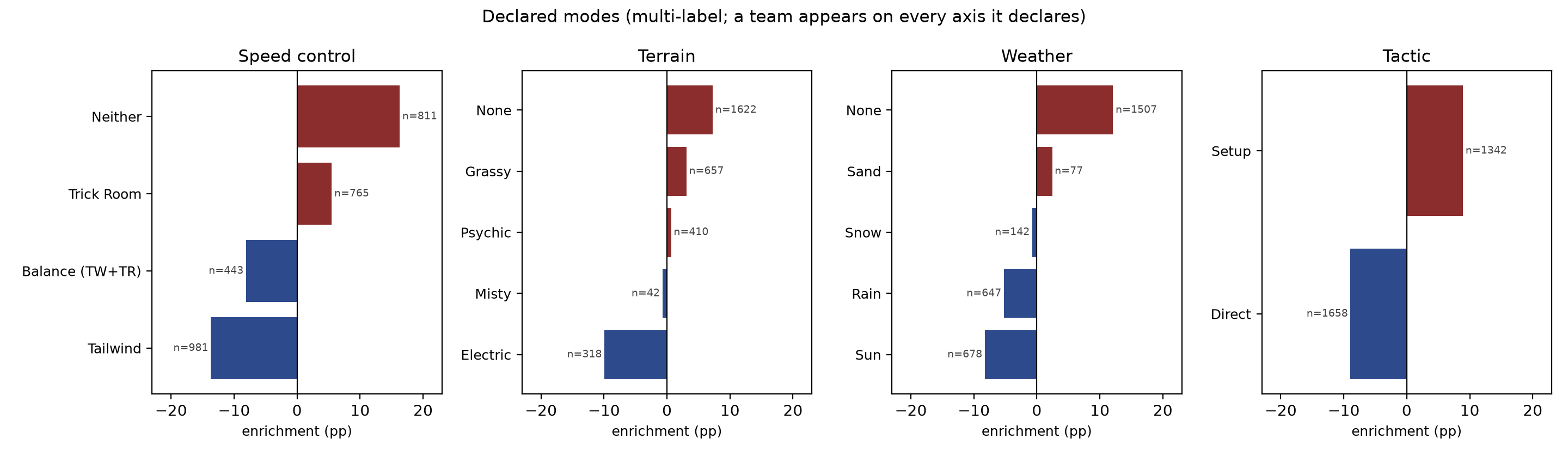}
  \caption{Each bar is a group's share of the lowest $p_{\text{pilot}}$ tenth
  minus its share of all $3{,}000$ teams. Positive means a narrower edge over
  \textsc{SH}. $n$ is the number of teams in the group
  (\S\ref{sec:analysis:archetype}).}
  \label{fig:modes}
\end{figure*}

\subsection{Action representation}
\label{sec:analysis:plateaus}
On an earlier checkpoint, one change to how actions are featurized, with
the same weights and no further training, moved win rate on every
scripted opponent. Against \textsc{Random}, \textsc{MaxP}, and
\textsc{SH} it rose from $83$, $42$, and $30\%$ to $93$, $56$, and $44\%$
($n{=}1000$ each, disjoint CIs).

A pooled win rate does not distinguish a bad choice from an
inexpressible one. The action head scores each legal candidate from its
feature vector; candidates that share a vector receive the same
probability regardless of training (\S\ref{sec:system:state}). That
collision occurred on switches the features did not separate, so the
policy sampled uniformly among them. It was found by inspecting
individual decisions, not from the aggregate.

\subsection{Why decision-time search lost}
\label{sec:analysis:search}
Search is usually a reliable lever in imperfect-information game AI
\cite{deepstack,libratus}, and it works in Pok\'emon singles:
foul-play~\cite{foulplay} reaches high ladder ranks with Monte-Carlo
tree search over \texttt{poke-engine}, which enumerates a move pair
exactly. That engine is singles-only. Our hand-crafted damage,
accuracy, and speed estimate is not exact. We tried depth-1
equilibrium search on an already-trained policy: passive/greedy
$\times$ argmax/sample, two leaf evaluators. All eight variants sat
$25$--$30$\,pp below the no-search baseline, each with a 95\% interval
disjoint from it (Table~\ref{tab:search}).

\begin{table}[ht]
\centering
\caption{Win rate (\%) vs.\ the rule-based heuristic with decision-time
search on, $n{=}500$ per cell, all nine cells measured in one batch on the
reported checkpoint. Every configuration falls $25$--$30$\,pp below the
no-search baseline.}
\label{tab:search}
\begin{tabular}{lcc}
\toprule
 & \multicolumn{2}{c}{Leaf evaluator} \\
\cmidrule{2-3}
Search configuration & PPO value & Win-prob critic \\
\midrule
No search (baseline) & \multicolumn{2}{c}{$60.2\ [55.8,\,64.4]$} \\
Passive\,$+$\,argmax & $33.4$ & $33.6$ \\
Passive\,$+$\,sample & $33.2$ & $34.0$ \\
Greedy\,$+$\,argmax  & $35.6$ & $30.2$ \\
Greedy\,$+$\,sample  & $30.2$ & $29.8$ \\
\bottomrule
\end{tabular}
\end{table}

We checked the two obvious other explanations. The leaf evaluator is not it:
a calibrated win-probability critic and the PPO value head fail by about the
same amount ($31.9$ vs $33.1$ mean win rate, $p{=}0.42$). foul-play also
succeeds with a hand-written evaluator, so a crude leaf can be enough when
the transition is exact. The opponent model is not it either: a greedy reply
and ignoring the reply differ by less than a point ($p{=}0.85$). That leaves
the simulator. We measured it on human replays instead of arguing from the
implementation. Showdown rolls damage uniformly over $[0.85, 1.00]$, so a
faithful estimator lands in that window every time; ours lands there
$13.4\%$ of the time and announces a knockout that does not happen on $35\%$
of the knockouts it predicts. The estimator over-predicts damage on both
sides. Incoming attacks look more lethal than they are, so search starts to
Protect and switch. The knockout differential flips from $+0.5$ without
search to $-1.0$ with it.

Adding back the terms the estimator omits (stat stages, status, the Doubles
spread falloff) leaves it still far outside the roll window, because EVs and
natures cannot be recovered from a replay at all. The binding constraint
is the transition model: at depth 1 the search already scores states that
will not occur. foul-play also searches deeper than we do, so this
experiment cannot separate depth from fidelity, and the fast exact engine
it relies on covers singles only.

\subsection{Archetype enrichment}
\label{sec:analysis:archetype}
Figure~\ref{fig:modes} groups teams by the modes they declare.
Each bar is a group's share of the lowest $p_{\mathrm{pilot}}$
decile minus its share of all $3{,}000$ teams: positive means the
edge over \textsc{SH} is narrowest. We report tail share rather
than the group mean, because the tail is what localizes a
weakness. The same pattern appears on all four axes. Teams that
declare nothing are over-represented in that tail: no weather
($+12$\,pp), no speed control ($+16$), no terrain ($+7$), or
setup ($+9$).

A declared mode supplies a timer. Tailwind lasts four turns, Trick
Room five; weather and terrain work the same way. While the timer
is up the team is favoured. That duration is already an input: the
field token carries the remaining turns of Tailwind, Trick Room,
and terrain (\S\ref{sec:system:state}), so the policy can read a
countdown. A team with no declared mode has no such clock. It has
to build an advantage from the board, and the board does not mark
that plan. This is consistent with the left tail, not a proof that
the countdown is why those teams play well. Carrying two speed
modes is among the best archetypes: some timer is nearly always
running. A weaker second factor is what the timer pays. Rain and
sun multiply damage and lead the weathers; sand and snow raise
only a defensive stat and sit near the noise floor.

One likely contributor is the reward: the potential in \eqref{eq:phi}
scores only the current board, so a plan that pays off later earns no
dense reward while it is being set up.

\subsection{Qualitative human play-testing}
\label{sec:analysis:human}
Six experienced VGC competitors, rated $1100$--$1500$ on the Showdown
doubles OTS Bo3 ladder, played 14 games against the agent in seven
two-game sets. Within each set, team assignments were reversed between
games to reduce confounding by team strength. The agent won two games
and lost twelve. Participants, teams, and decoding modes were not
balanced, and multiple games came from the same players; this record is
therefore descriptive rather than an estimate of performance against
the ladder population. We use the games only for qualitative diagnosis.

Three limitations appeared across the observed games. First, the
agent was more competitive against the $1100$--$1300$ players when
piloting teams with an explicit aggressive mode, such as rain or
Tailwind, than when piloting balanced teams without one. This matches
the per-team pattern in Figure~\ref{fig:modes}, but does not isolate team
mode from player or matchup effects. Second, the $1400$--$1500$ players
defeated the agent across the tested teams, illustrating that parity with
\textsc{SH} does not imply parity with strong human play. Third, action
decoding exposed a trade-off: argmax produced predictable lines, whereas
sampling occasionally selected poor actions. Because decoding modes were
not controlled, we treat this as a qualitative failure mode rather than
a comparison of decoding methods.

These observations motivate explicit representations of longer-horizon
team plans, objectives that improve the full action distribution rather
than only its mode, and evaluation against adaptive opponents under a
standardized schedule.

\section{Conclusion}
\label{sec:conclusion}

We trained one VGC doubles policy by cloning from a large replay corpus
and then refining with PPO on a small team pool, with a learned
bring-4/lead-2 preview model. Evaluation used the poke-env scripted
ladder and a small human playtest.

We find that holding a team out of cloning barely changes how well the
agent plays it, whereas the agent plays best on the teams PPO trained on.
Teams as popular in the replays as those, but never seen by PPO, land
between them and less popular teams. Some of that lead is from PPO, and
the rest is from how often the teams appear in the replays. Teams that
declare no mode like weather, terrain, or speed control more often have
lower piloting scores. Learned preview is worth about five points against
\textsc{SH}.

\paragraph{Limitations and future work.}
The reported games are against scripted opponents, with a small human
playtest. Ranked play in the official open-team-sheet best-of-three
format, scored by a ladder rating, is the next evaluation. Integrating
search requires a more accurate damage model. Teams that declare no mode
like weather, terrain, or speed control still need a representation for
plans the board does not mark.

\bibliographystyle{ACM-Reference-Format}
\bibliography{refs}

\end{document}